\pdfoutput=1 
\documentclass[11pt]{article}

\usepackage[utf8]{inputenc}
\usepackage[T1]{fontenc}
\usepackage{lmodern}
\usepackage[a4paper,margin=2.5cm]{geometry}
\usepackage{amsmath,amssymb}
\usepackage{graphicx}
\usepackage{booktabs}
\usepackage{multirow}
\usepackage{float}
\usepackage[caption=false]{subfig}   
\usepackage[font=small,labelfont=bf]{caption}
\usepackage{authblk}
\usepackage[numbers,sort&compress]{natbib}
\usepackage[hidelinks]{hyperref}
\IfFileExists{orcidlink.sty}{\usepackage{orcidlink}}{%
  \newcommand{\orcidlink}[1]{\href{https://orcid.org/##1}{\textsuperscript{\textsf{iD}}}}}

\title{Weakly Supervised Detection of Motor Tics in Whole-Body Video Using Clip-Level Labels}

\author[1]{Rica Schulze~\orcidlink{0009-0001-7460-7513}}
\author[1]{Lena Harkämper}
\author[2]{Nele Brügge~\orcidlink{0009-0006-2039-423X}}
\author[3]{Ronja Schappert~\orcidlink{0000-0002-4738-5310}}
\author[3]{Julius Verrel~\orcidlink{0000-0001-5850-5202}}
\author[4,5]{Veit Roessner~\orcidlink{0000-0002-1873-7081}}
\author[6,7]{Christian Beste~\orcidlink{0000-0002-2989-9561}}
\author[3]{Alexander Münchau~\orcidlink{0000-0002-3219-2284}}
\author[1,8]{Sebastian Fudickar~\orcidlink{0000-0002-3553-5131}\thanks{Correspondence: \href{mailto:sebastian.fudickar@uni-luebeck.de}{sebastian.fudickar@uni-luebeck.de}}}

\affil[1]{University of Luebeck, Section for Clinical Research IT (SKFIT), Institute of Medical Biometry and Statistics (IMBS), Lübeck, Germany}
\affil[2]{German Research Center for Artificial Intelligence, Lübeck, Germany}
\affil[3]{Institute of Systems Motor Science, University of Luebeck, Lübeck, Germany}
\affil[4]{Department of Child and Adolescent Psychiatry, Faculty of Medicine and University Hospital Carl Gustav Carus, TUD Dresden University of Technology, Dresden, Germany}
\affil[5]{German Center for Child and Adolescent Health (DZKJ), partner site Leipzig/Dresden, Dresden, Germany}
\affil[6]{Cognitive Neurophysiology, Department of Child and Adolescent Psychiatry, Faculty of Medicine, TU Dresden, Dresden, Germany}
\affil[7]{Cognitive Psychology, Faculty of Psychology, Shandong Normal University, Jinan, China}
\affil[8]{Fraunhofer Research Institution for Individualized Medical Technology and Engineering (IMTE), Lübeck, Germany}

\date{}

\begin{document}

\maketitle

\begin{abstract}
Automated motor tic detection from video could support scalable detection of motor tics in Gilles de la Tourette syndrome (GTS). However, existing approaches often rely on temporally detailed expert annotations. To overcome this drawback, this work therefore investigates weakly supervised motor tic detection in whole-body videos using 10-second clip-level labels, with training clips annotated by a non-expert and test clips annotated by a clinical expert. We evaluated five classification models using handcrafted motion features: random forest (RF), long short-term memory (LSTM), attention-based multiple instance learning (ABMIL), smoothness-enhanced ABMIL (SmABMIL), and transformer-based ABMIL (TransABMIL). For ABMIL and LSTM, RGB input and a combined RGB–handcrafted representation were additionally investigated. Handcrafted motion features yielded strong performance on the independent test set, which exclusively comprised clips from patients with GTS, with accuracy reaching 0.843 and F1 score reaching 0.868. Weak tics and tic-like non-tic movements remained particularly difficult to distinguish. RGB-only models performed weakly and inconsistently, and adding RGB to handcrafted features provided no consistent benefit.  Exploratory instance-level analyses suggested that ABMIL captured greater temporal variation in potentially tic-related instances, whereas the instance-level scores of RF and LSTM showed less temporal differentiation. Overall, the results demonstrate the feasibility of weakly supervised whole-body motor tic detection, while highlighting subtle movement discrimination, visual representation learning, and validated temporal localization as important directions for further study.
\end{abstract}

\noindent\textbf{Keywords:} Gilles de la Tourette syndrome; motor tic detection; weakly supervised learning; multiple instance learning; handcrafted motion features; human pose estimation


\section{Introduction}

Gilles de la Tourette syndrome (GTS) is a chronic neurodevelopmental disorder characterized by sudden, rapid, recurrent, nonrhythmic movements (motor tics) and vocalizations (phonic tics)~\cite{Tourette_Johnson_2023}. Motor tics involve single muscle groups or body parts (simple) or coordinated movement patterns (complex). They can vary considerably in appearance, complexity, and severity both between individuals and within individuals over time~\cite{Tourette_Johnson_2023, TicSeverity_Barnea_2016}, which makes reliable assessment particularly challenging. Clinical assessment largely relies on expert observation and standardized rating scales, such as the Yale Global Tic Severity Scale (YGTSS)~\cite{YGTSS_Leckman_1989} and the Modified Rush Video-Based Tic Rating Scale (MRVS-R)~\cite{MRVSRevised_Riechmann_2023}. While these methods provide valuable clinical information, manual video assessment is time-consuming, and ratings of low-intensity tics can show substantial inter-rater disagreement \cite{NeleAutomatedMotorTicDetection_Bruegge_2023}.

Machine learning (ML) offers the potential to support more automated and objective motor tic assessment. Video-based assessments can be used to automatically analyse human movements. Previous GTS-specific approaches have employed wearable sensors or supervised video analysis, often focusing on facial or head-based motor tics~\cite{TicDetection_Bernabei_2010,TheHumanTicDetector_Cernera_2022,DLTicDetection_Barua_2021,NeleAutomatedMotorTicDetection_Bruegge_2023}.  Other recent work has reduced the dependence on detailed annotations through unsupervised pretraining~\cite{TicDetectionUnsupervised_Wu_2021} and weakly supervised learning~\cite{TicDetectionMIL_Wu_2023,brugge2026weakly}. One approach to weakly supervised learning is multiple instance learning (MIL), in which labels are assigned to groups of instances (bags) rather than to individual instances~\cite{CARBONNEAU2018MIL}. In the context of motor tic detection, this allows models to be trained using clip-level labels without requiring annotations of individual tic events. In particular, Brügge et al. ~\cite{brugge2026weakly} demonstrated that MIL can leverage coarse video-level supervision to detect and temporally localize facial motor tics. However, existing approaches are often constrained by specialized sensing systems, detailed annotation requirements, or limited to facial and head movements, leaving the detection of heterogeneous whole-body motor tics under coarse supervision largely unexplored.

Motivated by this research gap, this study investigates weakly supervised whole-body motor tic detection, guided by the following research questions:

\begin{enumerate}
    \item RQ1: To what extent can weakly supervised machine learning models detect whole-body motor tics using only non-expert, clip-level annotations?
    \item RQ2: How does the choice of machine learning architecture affect classification performance and generalization in weakly supervised whole-body motor tic detection?
    \item RQ3: How does the choice of input representation (pose-derived motion features, RGB frames, or their combination) affect clip-level motor tic classification performance in LSTM-MIL and ABMIL?
\end{enumerate}

To answer these questions, we investigate weakly supervised whole-body motor tic detection using 10-second video clips with only clip-level annotations. We evaluate five machine learning models: a random forest (RF)-based pipeline inspired by MIL, a long short-term memory (LSTM)-based MIL model \cite{LSTMMIL_Wang_2021}, and three attention-based MIL architectures (ABMIL \cite{ABMIL_Ilse_2018}, smoothness-enhanced ABMIL (SmABMIL), and transformer-based ABMIL (TransABMIL) \cite{SmABMIL_Castromacias_2024}). All models are trained on non-expert labels. Handcrafted motion features derived from whole-body pose keypoints constitute the primary input representation. For LSTM and ABMIL, we additionally investigate models operating on RGB frames and combined RGB–handcrafted representations to assess whether visual appearance information provides complementary value. Beyond overall classification performance, we investigate how classifier architecture and input representation affect generalization and error profiles. Shapley Additive exPlanations (SHAP)~\cite{SHAPunifiedapproachinterpretingmodel_Lundberg_2017} and gradient-weighted class activation mapping (Grad-CAM)~\cite{Grad-CAM_Selvaraju_2019} are used to examine the information underlying model predictions, while model-specific instance scores are analyzed in an exploratory manner to assess whether temporally differentiated information about tic-related movements emerges despite the absence of instance-level supervision.

\section{Related Works}
\label{sec:related_works}
Despite its clinical relevance, automated  tic detection in GTS remains a sparsely explored research area with only a limited number of existing approaches.

Previous approaches to automated motor tic detection have relied on wearable or specialized sensing systems, including accelerometers~\cite{TicDetection_Bernabei_2010}, combined EMG and accelerometer measurements~\cite{TheHumanTicDetector_Cernera_2022}, and wireless sensing~\cite{DLTicDetection_Barua_2021}. However, these approaches were limited by factors such as participant-specific training, restricted sensor coverage, or evaluation on simulated tics.

Recent work has extended tic detection to video recordings. Brügge et al.~\cite{NeleAutomatedMotorTicDetection_Bruegge_2023} investigated supervised facial motor tic detection using an RF with handcrafted landmark-based features and a 3D ResNet-18 combining RGB facial video crops with facial landmarks, achieving 88--89\% accuracy. Similarly, Loewenstern et al.~\cite{automatic2025loewenstern} investigated automated facial tic detection using smartphone-based selfie videos. Beyond individual tic detection, Schappert et al.~\cite{automated2024schappert} demonstrated that the frequency and temporal clustering of automatically detected facial and head movements can support video-based discrimination between patients with GTS and healthy controls (HC).

Eye-related movements have also been investigated using automated video analysis. Verrel et al.~\cite{eye2026verrel} characterized abnormalities in eye-blinking frequency and spatiotemporal patterns in GTS, while Conelea et al.~\cite{automated2024Conelea} developed a supervised approach for detecting eye tics. The latter reported a decrease in AUROC from 0.89 to 0.74 when moving from random to subject-disjoint data splitting, highlighting challenges in generalization across individuals.

While these studies demonstrate the potential of video-based movement analysis in GTS, they focus on facial and head movements rather than whole-body motor tics. Furthermore, supervised tic detection approaches, such as those of Brügge et al.~\cite{NeleAutomatedMotorTicDetection_Bruegge_2023} and Conelea et al.~\cite{automated2024Conelea}, rely on temporally detailed expert annotations. To reduce this annotation burden, ~\citet{TicDetectionUnsupervised_Wu_2021} combined unsupervised contrastive pretraining on unlabeled videos with supervised LSTM-based tic classification, achieving up to 90.57\% average accuracy. However, the supervised classification stage still required manually annotated tic onset and offset timestamps.

Weakly supervised learning offers a promising alternative to conventional supervised approaches by enabling learning from coarse labels and thereby reducing annotation effort. MIL provides a suitable framework for this setting. Methodologically, MIL has evolved from conventional pooling strategies toward learnable mechanisms for modeling instance relevance and inter-instance relationships.~\citet{ABMIL_Ilse_2018} introduced ABMIL, which aggregates instance embeddings into a bag representation using learned attention weights. More recent approaches incorporate self-attention, graph-based representations, and transformer-inspired architectures~\cite{MILSurvey_Waqas_2024}.

In medical video analysis, MIL has been applied to depression detection from facial expressions~\cite{wang2020depression}, polyp frame detection in colonoscopy videos~\cite{tian2022contrastive}, and stress detection from facial videos~\cite{bruegge2026stress}. In the latter application, strong bag-level classification performance was achieved despite the absence of temporally detailed annotations, while instance-level scores provided complementary insights into model behavior. 

Within GTS tic detection, ~\citet{TicDetectionMIL_Wu_2023} applied MIL in combination with a 3D CNN for video-based facial tic detection using coarse video-level labels. One-minute videos were modeled as bags of temporal instances, with anomaly-based instance scores used to identify tic-related segments. The approach achieved 91.02\% accuracy, but performance was lower for healthy controls. More recently, ~\citet{brugge2026weakly} proposed a weakly supervised approach for facial motor tic detection and temporal localization. Their method combines contrastive learning for facial video representation with a score-driven top-k MIL strategy, in which the number of selected instances is adapted using subject-level information on tic occurrence. This substantially reduces the need for temporally detailed annotations during training while enabling instance-level tic detection. 

While substantially reducing annotation requirements, these approaches have so far been applied primarily for facial regions and head-based motor tics. Moreover, there is little systematic evidence on how MIL architectures affect performance and generalization, particularly for challenging cases such as subtle tics and non-tic movements. This work addresses these research gaps by evaluating several MIL-based classifiers for weakly supervised whole-body motor tic detection from videos.

\section{Materials and Methods}
\label{sec:methods}

\begin{figure*}[!h]
    \centering
    \includegraphics[width=\textwidth]{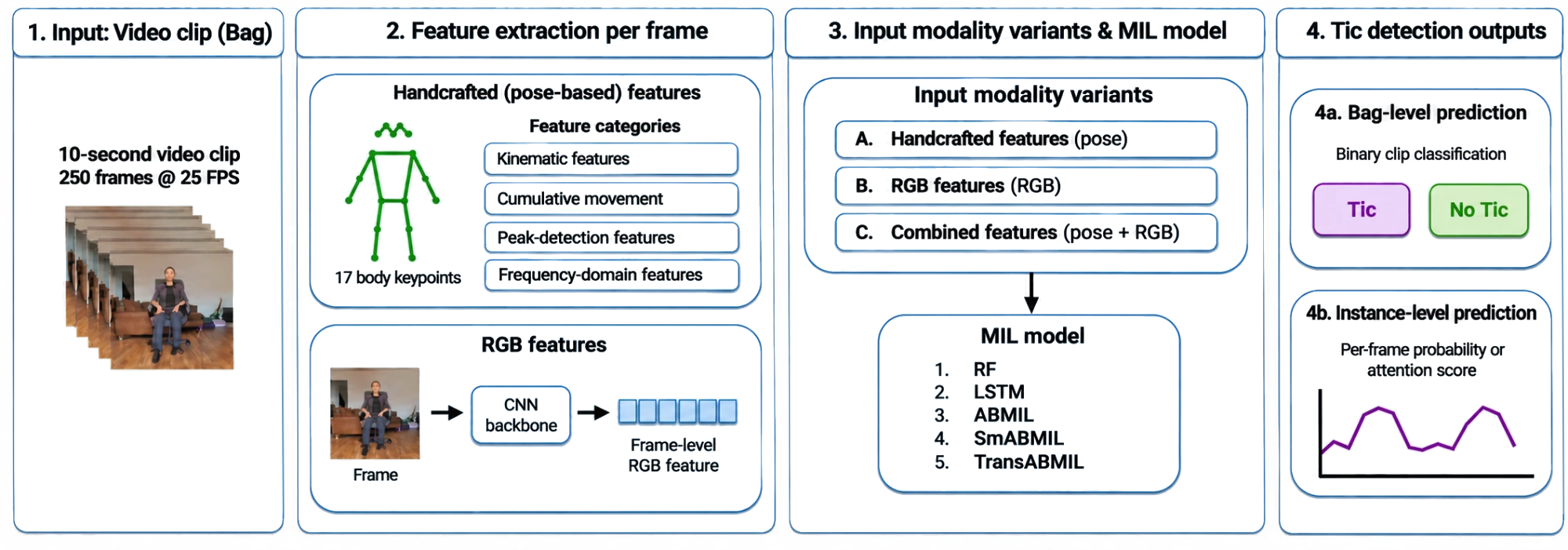}
\caption{Overview of the weakly supervised pipeline for motor tic detection in whole-body video recordings. Handcrafted motion features are derived from 17 body keypoints, while RGB features are extracted using a CNN backbone. Three input representations are investigated: handcrafted features, RGB features, and their combination. The resulting frame-level feature vectors are processed by five machine learning architectures (RF, LSTM, ABMIL, SmABMIL, and TransABMIL) for clip-level \textit{tic-positive}/\textit{tic-negative} classification. Selected models additionally provide instance-level probabilities or attention scores for exploratory temporal analysis.}
\label{fig:Pipeline}
\end{figure*}

The overall weakly supervised motor tic detection pipeline is illustrated in Figure~\ref{fig:Pipeline}. The approach operates on 10-second video clips using only clip-level labels (\textit{tic-positive} and \textit{tic-negative}) for training (RQ1). To investigate the influence of model architecture (RQ2) and input representation (RQ3), we evaluated five machine learning models using handcrafted motion features derived from whole-body pose keypoints, RGB-based features, or their combination.
In addition to the classification experiments, we employed SHAP and Grad-CAM analyses to examine the information contributing to model predictions, while selected models are further analyzed at the instance level to explore temporal differentiation within clips.

\subsection{Dataset Description}
\label{sec:Dataset}

\paragraph{Dataset Source}
The dataset comprises 414 MRVS-based~\cite{MRVSRevised_Riechmann_2023} video recordings from 217 subjects, including 197 recordings from 108 patients with GTS and 217 recordings from 109 healthy controls. Recordings include whole-body and head-to-shoulder views with and without an examiner present. We considered only the five-minute whole-body recordings and divided them into 10-second clips (bags), yielding up to 30 clips per recording. Recordings were acquired at either 25 or 50 FPS. Recordings acquired at 50 FPS were downsampled by retaining every second frame, resulting in a frame rate of 25 FPS. Clips were excluded if the full body was not visible, an examiner entered or left the scene, or participants put on or removed a respirator mask.

\paragraph{Annotation and Dataset Construction}

Each 10-second clip was labeled as \textit{tic-positive} if at least one motor tic occurred and as \textit{tic-negative} if no tic occurred. Ambiguous clips were excluded. The annotation focused on motor tics involving the torso, limbs, or complete head movements, while isolated facial movements were excluded. Hand and foot movements were included only if the corresponding wrist or ankle also moved. Although extra movements that resemble tics can occur in healthy individuals~\cite{ExtraMovementsHealthyPeople_Bartha_2023}, HC clips were labeled as \textit{tic-negative} in accordance with the study’s diagnostic grouping. We created three different datasets:  

\begin{itemize}

    \item \textbf{Training set:} The complete training set comprises 2,755 \textit{tic-positive} clips from 83 GTS subjects and 2,913 \textit{tic-negative} clips (1,219 from 71 GTS subjects and 1,694 from 65 HC subjects). To maintain an approximately balanced class distribution, only a subset of the available HC recordings was included. This dataset was annotated by a non-expert without medical training or prior expertise in tic assessment, who received instructions on how to distinguish motor tics from non-tic movements. 

    \item \textbf{Test set:} The test set initially comprised 114 clips from nine GTS subjects. Six clips were excluded due to uncertainty during expert annotation, resulting in 60 \textit{tic-positive} and 48 \textit{tic-negative} clips. A non-expert selected clips to include an approximate balance of \textit{tic-positive} and \textit{tic-negative} examples and potentially ambiguous movements; a clinical expert then assigned the final labels. 

    \item \textbf{Challenge:} This set comprises 20 clips from eleven subjects (eight GTS, three HC) and was designed to examine performance across four movement categories: (1) still (n = 5), comprising largely motionless subjects; (2) non tic movement (n = 5), including movements such as postural adjustments, leg restlessness, and stretching; (3) weak tics (n = 6), comprising subtle, low-amplitude motor tics; and (4) strong tics (n = 4), comprising pronounced, high-amplitude motor tics. The distinction between weak and strong tics was based on visually assessed movement amplitude and prominence. A non-expert initially selected five clips per category. The final assignment to the four categories was performed by a clinical expert, who reassigned one clip from strong to weak tics. 

\end{itemize}

All three datasets were subject-disjoint, with no subject appearing in more than one set.

\subsection{Feature Extraction Methods}
\label{sec:Feature Extraction Methods}

To assess the influence of input representation on motor tic detection performance (RQ3), we examined handcrafted motion features and RGB-based representations.

\subsubsection{Handcrafted Feature Extraction}
 
The human pose keypoints were detected by processing each video frame using MediaPipe's BlazePose model \cite{BlazePose_Bazarevsky_2020}. From the detected pose landmarks, a predefined set of 17 keypoints was extracted, including the nose, eyes, ears, shoulders, elbows, wrists, hips, knees, and ankles. Frames with no valid detections or more than 50\% missing keypoints were discarded, and clips with fewer than 200 valid frames were excluded. Keypoint coordinates were then normalized at the clip level using the median shoulder distance for scaling and the mean hip position for centering. Clips without reliable shoulder or hip detections were excluded.

A sliding-window scheme with configurable window and step sizes was used, with both parameters determined during hyperparameter tuning. Windows were generated according to the selected step size across the clip. If the next window would exceed the clip's length, its start position was adjusted so that the final window ended at the last frame. 

Four complementary feature blocks were computed, each using independently optimized window and step sizes to capture different temporal scales:

\paragraph{Kinematic Features}
Kinematic features were computed in two variants, with the variant selected during hyperparameter optimization: \textit{Frame-To-Frame-Aggregation} derives displacement (x, y), Euclidean distance, movement direction, and distance changes between consecutive frames and aggregates them within each window using mean, minimum, maximum, and standard deviation. Together with the spatial variance and coordinate range, this yields 24 features per keypoint. \textit{Window-Endpoint-Displacements} describe the displacement, distance, and direction between the first and last frame of each window, complemented by coordinate variance and range, resulting in 8 features per keypoint.

\paragraph{Cumulative Movement Features}
Cumulative movement features were derived from positive and negative frame-to-frame coordinate differences within each window. From these differences, the following features were derived: The total sum of positive and negative movements, the maximum sum of consecutive movements in positive and negative directions (and the corresponding per-frame average), as well as the largest and mean positive and negative step sizes. Features were computed separately for the x and y coordinates and subsequently averaged, yielding 10 features per keypoint.

\paragraph{Peak-Detection Features}
Peaks were detected in the keypoint speed signal, defined as the Euclidean norm of frame-to-frame positional differences. Six features were extracted per keypoint and window: The number of peaks, mean and maximum peak height, mean and maximum prominence, and mean temporal distance between successive peaks.

\paragraph{Frequency-Domain Features}
Frequency-domain features were derived from the x- and y-displacement signals. The signals were mean-centered and multiplied by a Hann window to reduce spectral leakage. Subsequently, the power spectrum was computed using a real-valued Fast Fourier Transform (rFFT), covering non-negative frequencies up to the Nyquist frequency of 12.5 Hz at a sampling rate of 25 Hz. Six features were extracted from each power spectrum: dominant frequency and its associated power, mean spectral power, spectral entropy, spectral centroid, and spectral bandwidth. Features were averaged across both axes, yielding six features per keypoint.
\\
\\
Overall, the four feature blocks yielded either 30 or 46 features per keypoint, depending on the selected kinematic variant. Across the 17 tracked keypoints, this resulted in frame-level representations of 510 or 782 features, respectively.

\subsubsection{RGB-Based Input Processing}
For the LSTM and ABMIL models, two additional input representations were evaluated: RGB-only input and a combination of RGB and handcrafted features. For RGB processing, a subject-centered crop was extracted from each frame. The crop center was determined from the mean midpoint between the left and right hip keypoints across all valid frames. Each frame was cropped to 1080 $\times$ 1080 pixels, with the crop coordinates constrained to the image boundaries, and subsequently resized to 256 $\times$ 256 pixels. The cropped frames were converted to RGB format, scaled to the range [0,1], and normalized according to the requirements of the respective feature extractor. Clips containing fewer than 200 valid frames were excluded, consistent with the handcrafted feature extraction procedure. For the combined representation, RGB frames and handcrafted feature vectors were temporally aligned using their corresponding timestamps and subsequently fused at the instance level within the respective model architecture.

\subsection{MIL-Model Adaptations and Implementations}
\label{sec:MIL-Model Adaptations and Implementations}
To investigate the influence of model architecture on classification performance and generalization (RQ2), we evaluated five models, comprising classical, recurrent, and attention-based MIL approaches: RF-MIL, LSTM-MIL, ABMIL, SmABMIL, and TransABMIL. Each 10-second clip constitutes a bag, with individual instances represented by frame-level handcrafted feature vectors, RGB frames, or their combination, depending on the input representation and model architecture. 

\paragraph{RF-MIL Implementation}
\label{sec:RF-MIL}
A RF-based MIL-inspired pipeline is employed using a two-stage top-k strategy. First, a frame-level RF classifier is trained on the flattened frame feature vectors, with each instance inheriting its corresponding bag label due to the absence of frame-level annotations. The resulting positive-class probabilities are used to retain the k highest-scoring frames from each bag.

In the second stage, the selected top-k instances are flattened into a single feature vector and used to train the final bag-level RF classifier. Thus, the first RF serves as an instance-scoring and selection mechanism, while the second performs the final bag-level classification.

\paragraph{LSTM-MIL Adaptations}
\label{sec:LSTM-MIL Adaptations}

The original implementation~\cite{LSTMMIL_Wang_2021} computed mutual information (MI) across all instances of a single fixed-length bag. To support batched variable-length bags, the MI-based loss was reformulated on a per-bag basis using masks to exclude padded instances. Fixed pooling was similarly replaced by mask-aware bidirectional pooling, combining the last valid forward state and the first backward state into a bag representation.

For handcrafted input, the original convolutional feature extractor for grayscale images was replaced by two linear projection branches: a global branch providing embeddings for sequential modeling by the LSTM and a local branch providing embeddings for MI regularization.

For bag-level classification, the pooled LSTM representation was passed through the classification head. For exploratory instance-level analysis, the same head was applied independently to each valid LSTM output to obtain frame-level probabilities.

For RGB input, the original grayscale feature extractor \cite{LSTMMIL_Wang_2021} was adapted to process three-channel video frames. For the combined input, the resulting RGB embeddings were concatenated with the aligned handcrafted features before being passed to the LSTM, while MI regularization remained restricted to the RGB embeddings produced by the CNN. The spatial CNN feature maps were retained for Grad-CAM analysis.

\paragraph{Attention-Based MIL Adaptations}
\label{sec:Attention-Based MIL Adaptations}

The attention-based MIL models were adapted from the original ABMIL~\cite{ABMIL_Ilse_2018}, SmABMIL~\cite{SmABMIL_Castromacias_2024}, and TransABMIL~\cite{SmABMIL_Castromacias_2024} architectures. For handcrafted input, the frame-level features were flattened and mapped to instance embeddings before the model-specific aggregation into a bag representation. For SmABMIL, each bag was additionally represented as a temporal graph using a symmetric adjacency matrix, where each instance was connected to its direct predecessor and successor. Padded instances were excluded from the graph.

For RGB input, each frame was independently encoded using a ResNet-18 backbone initialized with pretrained ImageNet weights and fine-tuned jointly with the ABMIL model. The original classification layer was removed, and global average pooling yielded a 512-dimensional feature vector per frame. The resulting embeddings were directly passed to the attention-based aggregation mechanism for clip-level classification, without explicit modeling of temporal dependencies between frames. For Grad-CAM analysis, the spatial feature maps before global average pooling were extracted from the same trained ResNet-18 backbone used for classification. 

\subsection{Experimental setup}
\label{sec:Metrics}

\paragraph{Evaluation Strategy}
The metrics accuracy, recall, precision and F1 score were evaluated. 
Five-fold cross-validation based on StratifiedGroupKFold was used on the training set to maintain comparable class distributions while ensuring subject-independent splits. For the RF, each fold comprised a training partition and a held-out fold. For the DL models, the training partition was further split in a subject-independent and stratified manner to obtain an additional validation set for early stopping. The best-performing model across the five folds was selected for final evaluation on the independent test and challenge sets.

\begin{table*}[t!]
\centering
\caption{Selected handcrafted feature configurations for each classifier.}
\resizebox{\textwidth}{!}{%
\begin{tabular}{lccccc}
\toprule
Classifier & Kinematic Variant & Kinematic & Cumulative Movement 
& Peak-detection & Frequency-domain \\
\midrule
RF 
& Frame-To-Frame-Aggregation
& $w=25, s=5$ & $w=125, s=5$ & $w=250, s=250$ & $w=25, s=25$ \\

LSTM 
& Window-Endpoint-Displacements
& $w=125, s=5$ & $w=125, s=5$ & $w=250, s=25$ & $w=25, s=12$ \\

ABMIL 
& Frame-To-Frame-Aggregation
& $w=25, s=12$ & $w=125, s=12$ & $w=12, s=5$ & $w=5, s=5$ \\

SmABMIL 
& Frame-To-Frame-Aggregation
& $w=25, s=5$ & $w=12, s=5$ & $w=25, s=12$ & $w=25, s=12$ \\

TransABMIL 
& Frame-To-Frame-Aggregation
& $w=12, s=5$ & $w=25, s=5$ & $w=25, s=5$ & $w=5, s=5$ \\
\bottomrule
\end{tabular}
}
\label{tab:optimization_feature_params}
\end{table*}

\paragraph{Hyperparameter Tuning}
\label{sec:Hyperparameter Tuning}

For models using handcrafted features, hyperparameter optimization was performed on the training set using five-fold cross-validation and Optuna~\cite{Optun_Akiba_2019} with AutoSampler. Optimization was conducted in two stages. First, the handcrafted feature configuration was optimized using default model parameters. The resulting feature configuration was then fixed, and model-specific hyperparameters were optimized separately for each classifier.

For each handcrafted feature block, the window size $w$ and step size $s$ and kinematic feature variants were optimized first. For the RF, the number of retained features was additionally optimized. Features were ranked using RF-derived importance scores aggregated across frames and keypoints, resulting in a final selection of the 40 highest-ranked features. The selected feature configurations are summarized in Table~\ref{tab:optimization_feature_params}.

Once the optimal feature configurations had been determined, they were kept constant during the subsequent optimization of model-specific hyperparameters. The selected model hyperparameters are summarized in Table~\ref{tab:model_hyperparameters}.

For the RGB-only and combined RGB-handcrafted variants, hyperparameters were selected through manual empirical evaluation because of the substantially higher computational and memory requirements. For the combined variants, the optimized handcrafted feature configurations of the corresponding handcrafted-only models were retained.

\begin{table}[t]
\centering
\caption{Selected model-specific hyperparameters for the handcrafted-feature models.}
\label{tab:model_hyperparameters}
\begin{tabular}{lll}
\toprule
Model & Hyperparameter & Value \\
\midrule
RF
 & Top-$k$ instances & 80 \\
 & Trees & 200 \\
 & Max. depth & None \\
 & Min. split samples & 5 \\
 & Min. leaf samples & 2 \\
\midrule
LSTM
 & Hidden dimension & 256 \\
 & LSTM layers & 1 \\
 & Embedding dimension & 128 \\
 & Bidirectional & True \\
 & Global MI weight & 0.1 \\
 & Local MI weight & 0.5 \\
 & Prior weight & 0.5 \\
\midrule
ABMIL
 & Attention dimension & 64 \\
 & Activation & tanh \\
 & Gated attention & False \\
\midrule
SmABMIL
 & Attention dimension & 256 \\
 & Activation & tanh \\
 & Sm mode & approx \\
 & Sm steps & 5 \\
 & Sm position & early \\
 & Spectral norm. & True \\
\midrule
TransABMIL
 & Pooling attention dim. & 128 \\
 & Activation & tanh \\
 & Gated attention & False \\
 & Transformer attn. dim. & 128 \\
 & Transformer layers & 1 \\
 & Attention heads & 4 \\
 & Transformer MLP & False \\
 & Self-attention & False \\
 & Transformer dropout & 0.2 \\
\bottomrule
\end{tabular}
\end{table}

\paragraph{Training Details}

All models (except RF) were trained using the Adam optimizer and early stopping based on validation loss (patience: 8; minimum epochs: 10). A batch size of 25 clips was used for handcrafted-feature models, whereas RGB-only and combined RGB–handcrafted models were trained with a batch size of 1 (clip-level) due to GPU memory limitations. Binary cross-entropy with logits was used as the classification loss, combined with the MI-based objective for the LSTM model. A cosine annealing schedule was used for learning-rate scheduling.
Spatial keypoint augmentation was explored but was not retained, as it did not improve cross-validation performance.

\subsection{Explainability and Exploratory Localization Analysis}

\paragraph{SHAP Analysis}
SHAP was used to analyze the contribution of handcrafted features to model predictions: Per cross-validation fold, SHAP values for the positive class (\textit{tic-positive}) were computed on the respective held-out fold using TreeExplainer for RF and DeepExplainer for the neural network models. For DeepExplainer, background samples were drawn from the corresponding training partition. Since predictions were generated at the clip level, SHAP contributions were aggregated across frames within each clip and subsequently across keypoints to obtain feature-type importance.

\paragraph{Grad-CAM Analysis}

To examine which image regions contributed to their predictions, Grad-CAM~\cite{Grad-CAM_Selvaraju_2019} was applied to the RGB-processing branches of the LSTM and ABMIL models. Class-discriminative activation maps were computed for the \textit{tic-positive} class using the gradients of the classification output with respect to the spatial feature maps of the final convolutional layer. As no spatial ground-truth annotations were available, the Grad-CAM results were evaluated qualitatively and were not interpreted as quantitative evidence of tic localization.

\paragraph{Exploratory Instance-Level Analysis}
We performed an exploratory instance-level analysis to examine whether models trained solely with clip-level labels exhibit temporally differentiated instance scores. The analysis was restricted to RF, LSTM, and ABMIL as representative examples of the RF-based, recurrent, and attention-based approaches, respectively.

As the three architectures do not provide equivalent instance-level outputs, model-specific scores were examined. For RF, the positive-class probabilities produced by the first-stage frame-level classifier were analyzed. For LSTM, the trained bag-level classification head was additionally applied to each valid time-step output of the LSTM to obtain frame-level scores. For ABMIL, the learned attention scores were used directly as instance-level scores. The resulting scores were analyzed and grouped according to the corresponding clip-level prediction outcome (TP, TN, FP, and FN). In addition, temporal score patterns were qualitatively examined for an exemplary clip.

Since no frame-level ground-truth annotations were available, these analyses were considered exploratory, and no quantitative evaluation of temporal tic localization was performed.

\begin{table*}[!t]
\centering
\caption{Classification performance of the MIL classifiers on the test and challenge sets.}
\label{tab:results_test}
\begin{tabular}{l|cccc|cccc}
\hline
& \multicolumn{4}{c}{\textbf{Test}} 
  & \multicolumn{4}{c}{\textbf{Challenge}} \\

\textbf{Classifier}
& Acc & F1 & Pre & Rec 
& Acc & F1 & Pre & Rec \\
\hline

RF  
& 0.824 & 0.857 & 0.781 & 0.950
& 0.650 & 0.588 & 0.714 & 0.500 \\
LSTM
& 0.843 & 0.868 & 0.812 & 0.933
& 0.650 & 0.588 & 0.714 & 0.500 \\
ABMIL
& 0.815 & 0.846 & 0.786 & 0.917
& 0.600 & 0.429 & 0.750 & 0.300 \\
SmABMIL
& 0.796 & 0.825 & 0.788 & 0.867
& 0.650 & 0.588 & 0.714 & 0.500 \\
TransABMIL
& 0.806 & 0.832 & 0.800 & 0.867
& 0.600 & 0.500 & 0.667 & 0.400 \\

\hline
\end{tabular}
\end{table*}

\begin{table*}[t!]
\centering
\caption{Classification performance on the four movement categories in the challenge set. Results indicate the number and percentage of correctly classified clips for each classifier.}
\begin{tabular}{l|cccc}
\hline
\textbf{Classifier} & \textbf{Still} & \textbf{Non tic movement} & \textbf{Weak tics} & \textbf{Strong Tics} \\
\hline
RF & 5/5 (100\%) & 3/5 (60\%) & 2/6 (33.33\%) & 3/4 (75\%) \\
LSTM & 5/5 (100\%) & 3/5 (60\%) & 1/6 (16.66\%) & 4/4 (100\%) \\
ABMIL & 5/5 (100\%) & 4/5 (80\%) & 0/6 (0\%) & 3/4 (75\%) \\
SmABMIL & 5/5 (100\%) & 3/5 (60\%) & 1/6 (16.66\%) & 4/4 (100\%) \\
TransABMIL & 5/5 (100\%) & 3/5 (60\%) & 0/6 (0\%) & 4/4 (100\%) \\
\hline
\end{tabular}
\label{tab:results_grouped}
\end{table*}

\begin{table*}[!tb]
\centering
\caption{Classification performance of LSTM and ABMIL using handcrafted, RGB, and combined RGB-handcrafted input.}
\label{tab:input_representation_comparison}
\begin{tabular}{lllcccc}
\toprule
Evaluation & Model & Input & Acc & F1 & Pre & Rec \\
\midrule
\multirow{6}{*}{Test}
& \multirow{3}{*}{LSTM}
& Pose
& 0.843 & 0.868 & 0.812 & 0.933 \\

&
& RGB
& 0.546 & 0.550 & 0.612 & 0.500 \\

&
& RGB+Pose
& 0.787 & 0.822 & 0.768 & 0.883 \\

\cmidrule(lr){2-7}

& \multirow{3}{*}{ABMIL}
& Pose
& 0.815 & 0.846 & 0.786 & 0.917 \\

&
& RGB
& 0.463 & 0.094 & 0.750 & 0.050 \\

&
& RGB+Pose
& 0.806 & 0.842 & 0.767 & 0.933 \\

\midrule

\multirow{6}{*}{Challenge}
& \multirow{3}{*}{LSTM}
& Pose
& 0.650 & 0.588 & 0.714 & 0.500 \\

&
& RGB
& 0.850 & 0.824 & 1.000 & 0.700 \\

&
& RGB+Pose
& 0.550 & 0.471 & 0.571 & 0.400 \\

\cmidrule(lr){2-7}

& \multirow{3}{*}{ABMIL}
& Pose
& 0.600 & 0.400 & 0.750 & 0.300 \\

&
& RGB
& 0.700 & 0.571 & 1.000 & 0.400 \\

&
& RGB+Pose
& 0.700 & 0.625 & 0.833 & 0.500 \\

\bottomrule
\end{tabular}%
\end{table*}

\section{Results}
\label{sec:results}

\subsection{Classification Performance}
Table~\ref{tab:results_test} summarizes the performance for the handcrafted feature models. On the test set, the LSTM achieved the highest accuracy (0.8426) and F1 score (0.8682). On the challenge set, the best-performing model using handcrafted features correctly classified 13 of 20 clips (65\%).

The category-wise results for the challenge set are shown in Table~\ref{tab:results_grouped}. Movement-free \textit{tic-negative} (still) clips were correctly classified by all configurations, while strong tics were generally detected well. Performance decreased for \textit{tic-negative} clips containing movements and was lowest for clips with weak tics, with only 0--33.3\% correctly classified.

Table~\ref{tab:input_representation_comparison} compares the three input representations for LSTM and ABMIL. On the test set, RGB-only input produced substantially lower performance than handcrafted features for both models. Combining RGB and handcrafted features markedly improved performance compared to RGB alone, approaching the performance of handcrafted features but remaining slightly lower in most cases.

On the challenge set, the pattern differed: RGB-only input achieved higher accuracy and F1 score than handcrafted features for both models, with the strongest result obtained by the RGB-based LSTM. The combined representation improved over handcrafted features for ABMIL.

\subsection{Model Interpretation and Exploratory Instance-Level Analysis}

\subsubsection{SHAP Feature Analysis}

\begin{figure}[!t]
    \centering
    \includegraphics[width=\columnwidth]{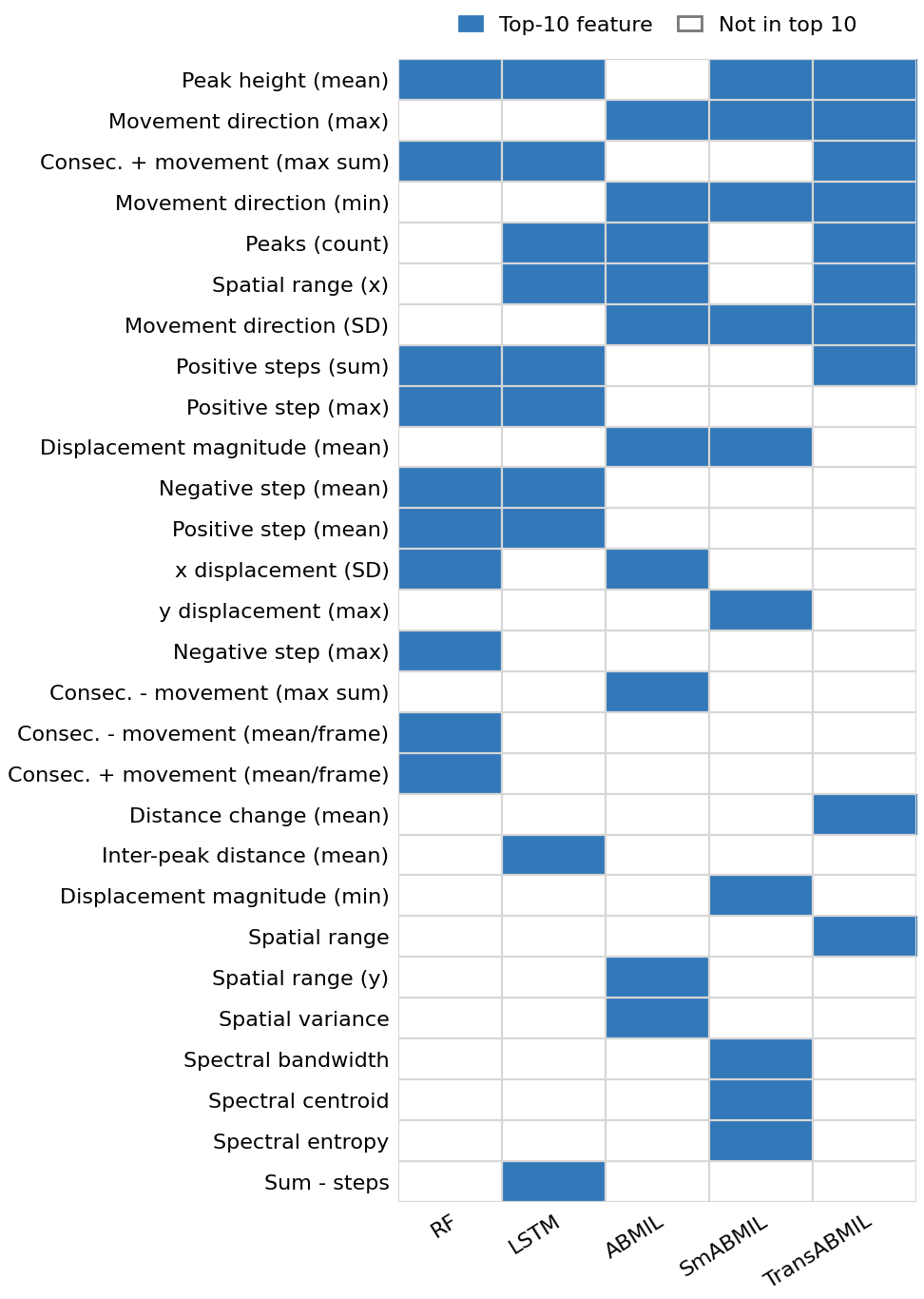}
\caption{Binary heatmap showing the overlap of the top 10 SHAP-ranked feature types across the evaluated models. Blue-colored cells indicate that a feature type was among the respective model’s top 10 most important features (white = not). Feature types are ordered by their frequency of occurrence across models.}
\label{fig:Overal_Featuretype_SHAP_analysis}
\end{figure}

Figure~\ref{fig:Overal_Featuretype_SHAP_analysis} compares the top 10 feature types of each classifier based on mean absolute SHAP values. \textit{Mean peak height} shows the largest overlap across classifiers, appearing among the top 10 feature types for four of the five models. Several additional feature types, including \textit{max frame-to-frame angle} and \textit{max sum consec pos steps}, occur among the top 10 for three classifiers. Overall, the top-ranked features include descriptors from all four handcrafted feature blocks: kinematic, cumulative movement, peak-detection, and frequency-domain features.

\subsubsection{Grad-CAM Analysis}

\begin{figure}[!tb]
    \centering

    \subfloat[LSTM\label{fig:gradcam_lstm}]{%
        \begin{minipage}[t]{0.47\textwidth}
            \centering
            \includegraphics[width=0.48\linewidth]
            {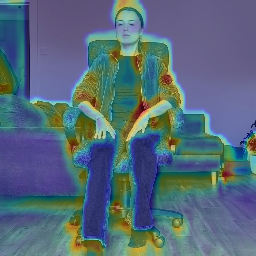}
            \hfill
            \includegraphics[width=0.48\linewidth]
            {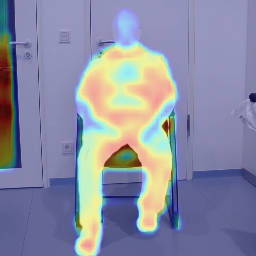}
        \end{minipage}
    }
    \hfill
    \subfloat[ABMIL\label{fig:gradcam_abmil}]{%
        \begin{minipage}[t]{0.47\textwidth}
            \centering
            \includegraphics[width=0.48\linewidth]
            {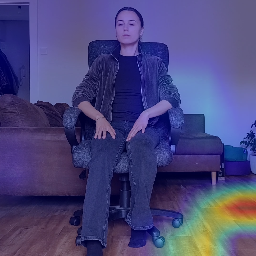}
            \hfill
            \includegraphics[width=0.48\linewidth]
            {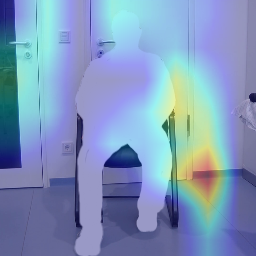}
        \end{minipage}
    }

    \caption{Grad-CAM visualizations for the RGB-based LSTM and ABMIL models on corresponding frames depicting the same tic-related movement. Within each model pair, the left image shows an anonymized frame, while the right image shows the reenacted scene. Regions with greater contributions to the tic prediction are indicated by warmer overlay colors, whereas cooler overlay colors indicate lower contributions. The clinical footage was anonymized to protect participant privacy.}
    \label{fig:gradcam_results}
\end{figure}

Figure~\ref{fig:gradcam_results} shows exemplary Grad-CAM visualizations for the RGB-based LSTM and ABMIL models. The clinical frame was anonymized solely for visualization purposes and was used in its original form during model inference. For the LSTM, the activation map largely focuses on the subject, particularly in the anonymized clinical frame. In the reenacted frame, relevant regions are also identified on the person, although parts of the background receive noticeable activation. In contrast, the ABMIL activation maps predominantly highlight background regions and show little focus on either the subject or the body region involved in the tic.

\subsubsection{Exploratory Instance-Level Analysis}

\begin{figure*}[!tb]
    \centering

    \resizebox{\linewidth}{!}{%
        \subfloat[\label{fig:rf_violin}]{%
            \includegraphics[width=0.33\linewidth]
            {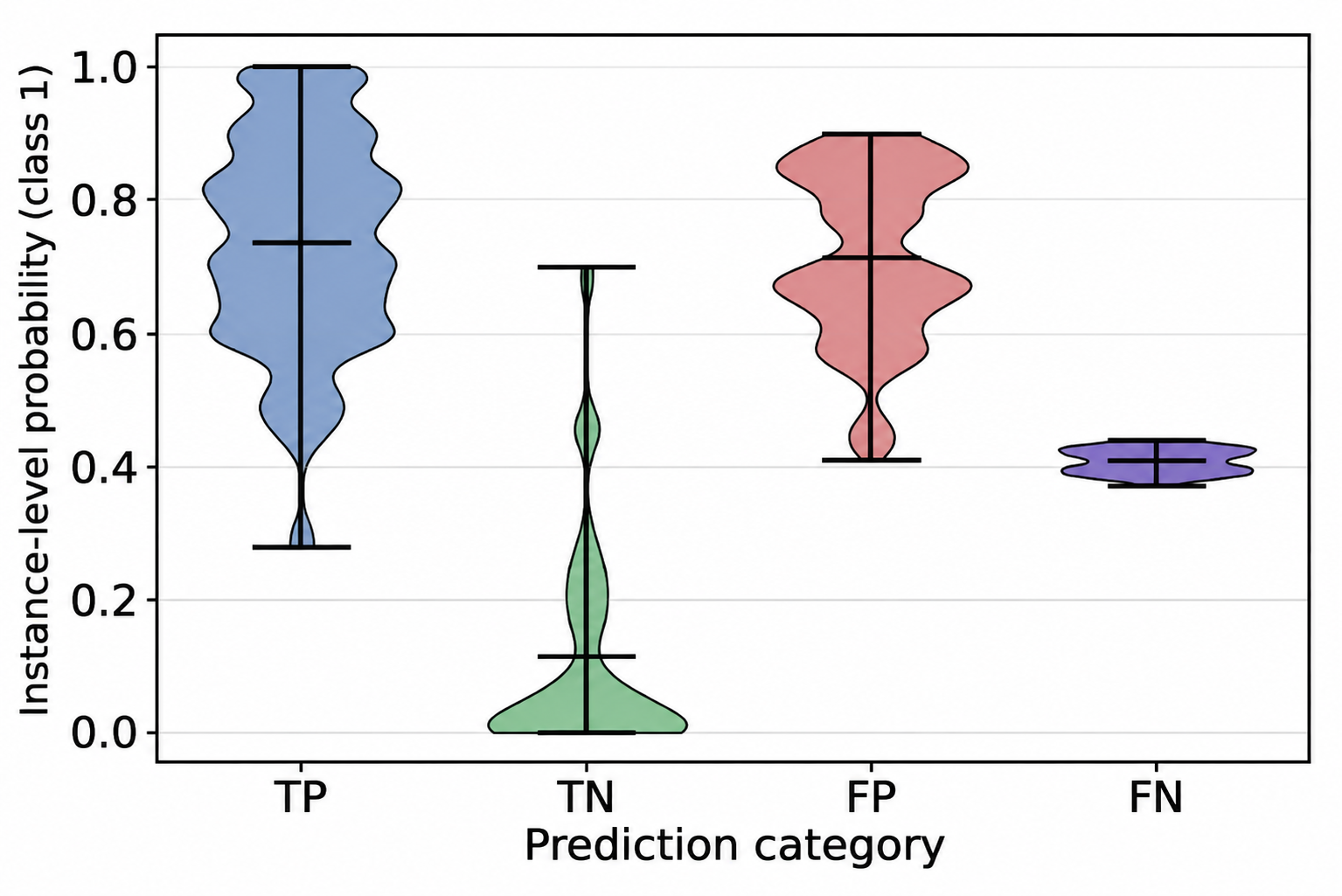}
        }%
        \hspace{1mm}%
        \subfloat[\label{fig:lstm_violin}]{%
            \includegraphics[width=0.33\linewidth]
            {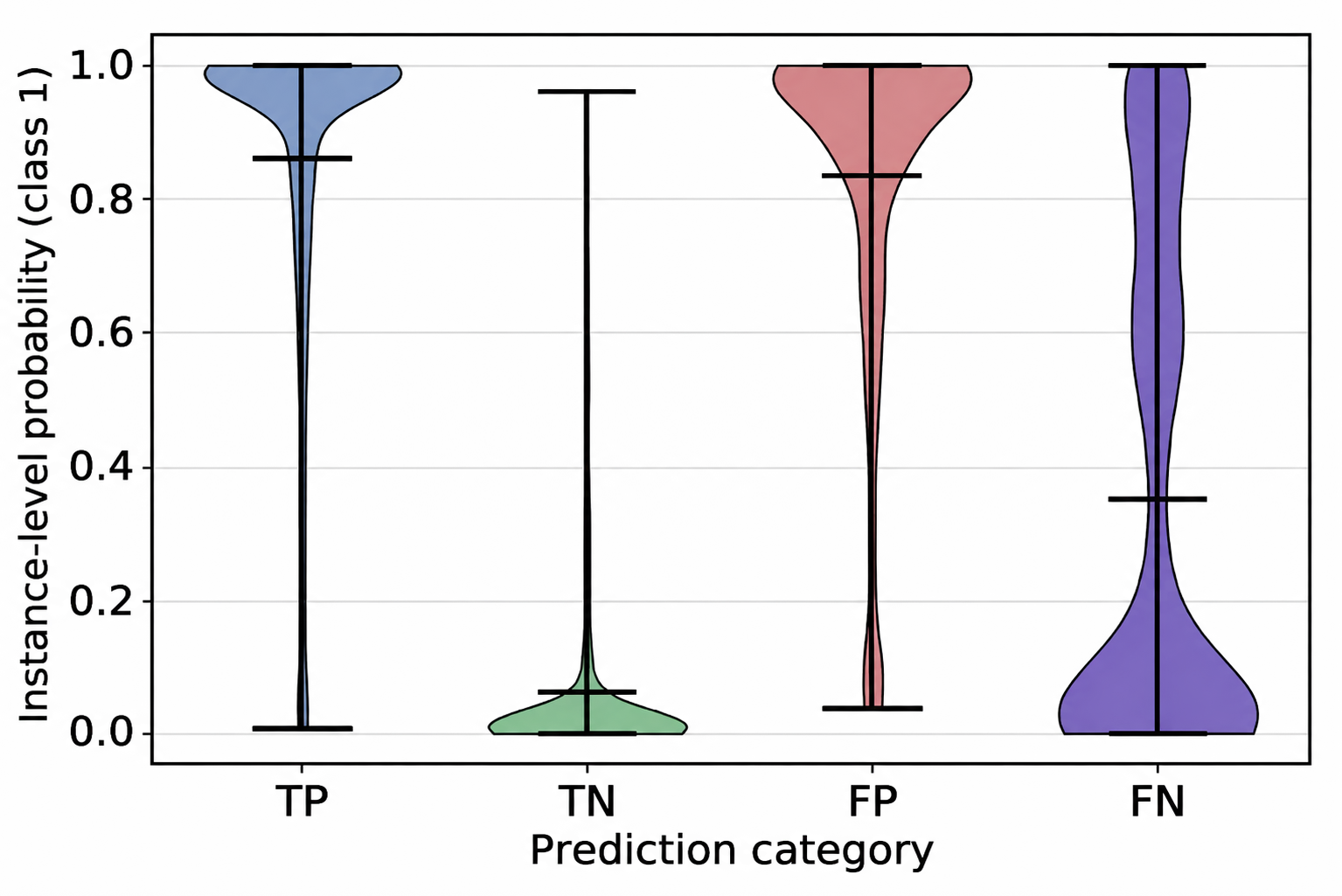}
        }%
        \hspace{1mm}%
        \subfloat[\label{fig:abmil_violin}]{%
            \includegraphics[width=0.33\linewidth]
            {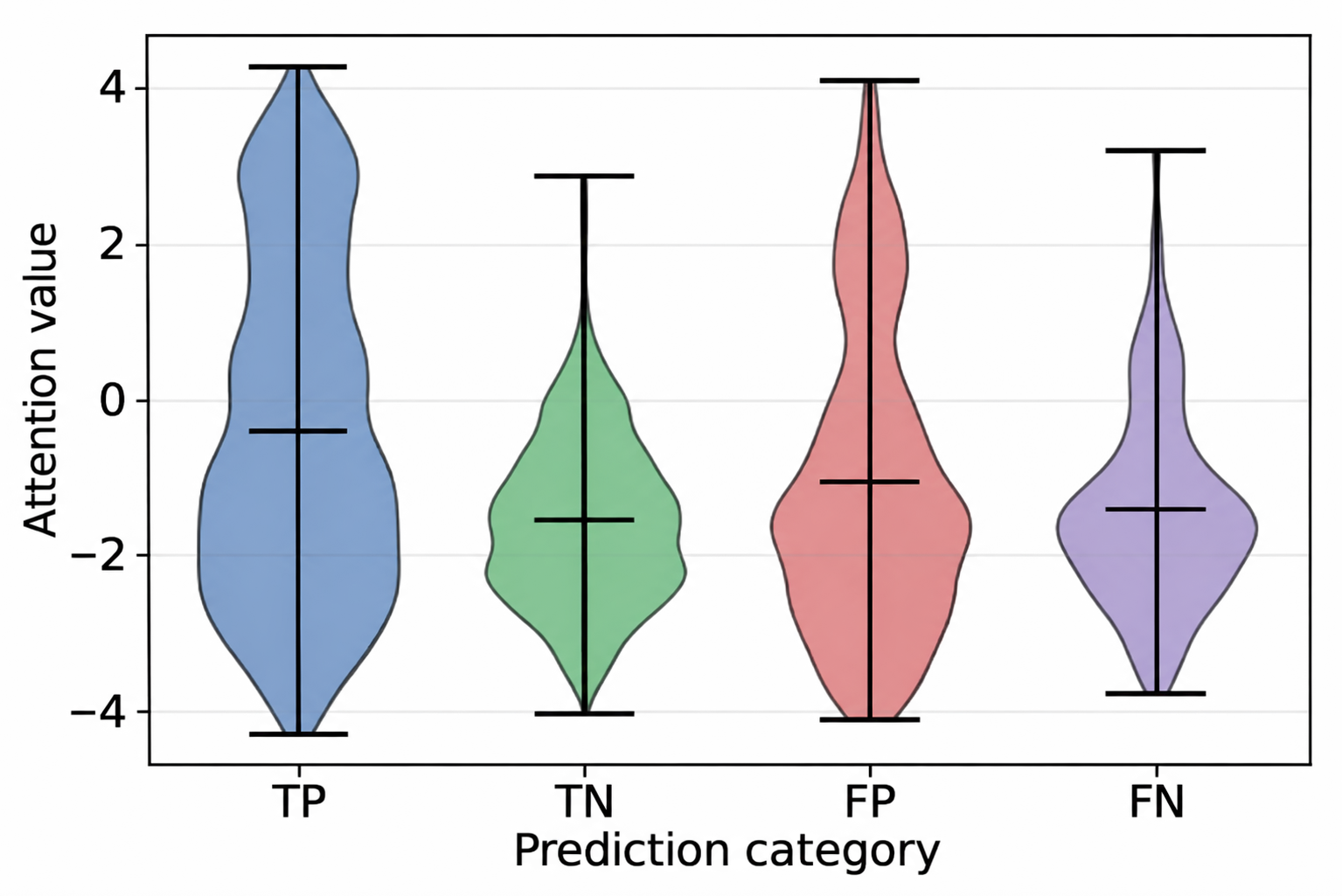}
        }%
    }

    \caption{Distribution of instance-level scores, grouped by bag-level prediction outcome (TP, TN, FP, and FN). Scores are model-specific and not directly comparable across architectures. (a) RF frame-level positive-class probabilities, (b) LSTM frame-level positive-class probabilities, and (c) ABMIL attention weights.}
    \label{fig:instance_score_distributions}
\end{figure*}

Figure~\ref{fig:instance_score_distributions} shows the distributions of instance-level scores, grouped by clip-level prediction outcome. For RF and LSTM, TP and FP clips predominantly showed high positive-class scores, whereas TN bags generally showed low scores. FN clips exhibited intermediate scores for RF and a broader distribution for LSTM. In contrast, ABMIL attention scores showed greater within-category variability, particularly for TP and FP clips.

A qualitative examination of selected TP clips further illustrated differences in temporal score patterns. RF and LSTM scores remained relatively high across the examined frames, with limited temporal variation. In contrast, ABMIL exhibited stronger variation, with higher attention frequently coinciding with more pronounced tic-related movement and lower attention with visually less active frames. However, this pattern was not consistent across all frames.

Overall, ABMIL showed greater temporal differentiation in instance-level scores than RF and LSTM in the examined data. However, without frame-level ground-truth annotations, these observations remain descriptive and do not permit quantitative evaluation of tic localization.

\section{Discussion}
\label{sec:discussion}

\subsection{Feasibility of Weakly Supervised Motor Tic Detection (RQ1)}

The results support the feasibility of weakly supervised motor tic detection from whole-body videos using only clip-level supervision. All classifiers achieved high performance on the test set, where the best model reached an accuracy of 0.843 and an F1 score of 0.868. These findings are consistent with previous work demonstrating the potential of weak supervision for video-based motor tic detection~\cite{brugge2026weakly}, while extending its application to whole-body video analysis.

Additionally, the models were trained predominantly using non-expert clip-level annotations, while the test set was independently annotated by clinical experts. The strong performance on this test set suggests that such non-expert annotations can provide sufficient supervision for models that generalize to expert-annotated data. This may reduce the need for expert involvement in the annotation process, particularly for temporally precise labeling of large training datasets, while clinical expertise remains essential for establishing reliable ground truth and characterizing tic phenomenology. Given the limited number of subjects in the test set, these findings should be considered a proof of concept and require further validation. 

Importantly, the independent test set exclusively comprised patients with GTS. The classification performance therefore reflects the ability of the models to distinguish between \textit{tic-positive} and \textit{tic-negative} clips within the GTS population rather than to differentiate between patients with GTS and healthy controls. 

Performance on the small challenge set was lower and highlighted limitations of the overall classification performance. While movement-free \textit{tic-negative} clips were consistently classified correctly and strong tics were generally detected reliably, performance decreased for \textit{tic-negative} clips containing movement and particularly for weak tics. This suggests that the models may be particularly sensitive to pronounced and rapid movements, while distinguishing subtle tics from non-tic movements remains challenging. However, the limited size of the challenge set warrants a descriptive interpretation of these findings.

\subsection{Classifier Architectures (RQ2)}

Overall, the considered five classifier architectures achieved comparable clip-level classification performance, suggesting that model architecture had only a limited influence on overall performance in the present setting. Among the neural network approaches, LSTM achieved the strongest performance on the test set. However, the difference is small and did not indicate a consistent advantage of any architecture across evaluation settings.

Notably, the comparatively simple RF approach remained competitive and showed relatively consistent performance across the evaluated datasets. This may partly reflect the use of task-specific handcrafted features that already encode relevant motion characteristics, such as movement peaks, directional changes, and cumulative movement. With the same types of handcrafted motion features as input, the more complex models showed no consistent advantage over the RF in clip-level classification.

\subsection{Input Representation (RQ3)}
The input representation had a substantial effect on classification performance. RGB-only input produced considerably weaker and less stable results than handcrafted motion features on the test set. One likely reason is the presence of visual information unrelated to tic movements, including background, clothing, and recording-specific characteristics. Although the fixed subject-centered crop ensured a consistent input size and retained extended limb movements, its large spatial extent also preserved substantial background information. This is reflected in the exemplary Grad-CAM visualizations (see Figure~\ref{fig:gradcam_results}): ABMIL primarily highlighted background regions, whereas LSTM showed a stronger focus on the subject. However, even this more plausible visual focus did not result in competitive RGB-only performance. Another possible explanation is that independently encoded RGB frames may provide limited information about tic-related movement dynamics. While the LSTM can model temporal dependencies between frame embeddings, ABMIL aggregates these embeddings without explicitly considering their temporal order. 

Combining RGB and handcrafted features substantially improved performance over RGB alone but did not consistently outperform handcrafted features. Thus, the current RGB pipeline provided little additional value while considerably increasing computational requirements. This conclusion is limited to the present implementation, which used a batch size of one clip, manual hyperparameter selection, and no image-based augmentation. Future work could investigate adaptive crops, body segmentation, visual augmentation, and pretrained spatiotemporal encoders. Since SHAP was applied only to handcrafted features, a modality-level analysis could additionally determine whether RGB information contributes meaningfully within the combined models.

RGB-only models achieved comparatively high performance on the 20 selectively constructed clips in the challenge set. Given the small sample size and inconsistent performance across evaluation settings, these results may reflect sampling variability or characteristics specific to the selected clips rather than robust RGB-based generalization.

Overall, handcrafted motion features provided the most reliable performance across the evaluated settings, with no consistent benefit from incorporating RGB information. Beyond classification performance, keypoint-based representations may also offer privacy-related advantages by enabling further processing without retaining the original RGB recordings data after pose extraction~\cite{impact2026stenger}.

\subsection{Interpretation of Handcrafted Features}

The SHAP analysis provides insight into which components of the handcrafted motion representation contributed most strongly to model predictions. Despite differences between classifiers, several feature types repeatedly appeared among the most influential features. Most notably, \textit{mean peak height} ranked among the top feature types for four of the five classifiers, while frame-to-frame angular changes and cumulative directional movement also showed substantial overlap across models.

These recurring features are consistent with motion characteristics potentially relevant to motor tics: Peak-based features quantify the number, height, prominence, and spacing of peaks in keypoint speed  and may capture brief bursts of movement, while angular and cumulative directional features characterize changes in movement direction and broader movement patterns over time. Their recurring importance suggests that both local movement changes and broader temporal patterns contributed to tic classification. However, these movement characteristics are not specific to motor tics, as similar movement patterns may also occur in other hyperkinetic movement disorders, such as myoclonus or chorea~\cite{szejko2022european}. The results on the challenge set further suggest that the models may be particularly sensitive to pronounced and rapid movements. 

Influential features were drawn from multiple handcrafted feature types rather than from a single dominant one, indicating that the models utilized information from different aspects of the motion representation.

\subsection{Interpretation of Instance-Level Scores and Potential for Temporal Localization
}

Since \textit{tic-positive} clips may contain both tic-related and non-tic frames, greater variation in instance-level scores within \textit{tic-positive} clips could indicate that a model distinguishes between potentially relevant temporal regions, with higher-scoring instances potentially corresponding to tic-related movements.

ABMIL showed substantial variation in attention scores within TP clips. RF also exhibited some variation in its instance-level probabilities, although less pronounced than for ABMIL, whereas LSTM probabilities were predominantly concentrated at high values. In the qualitative examination, RF and LSTM scores remained relatively high across frames, although tic-related movements received slightly higher scores for RF. In contrast, ABMIL attention varied more strongly, with higher attention frequently coinciding with more pronounced tic-related movement.

ABMIL attention may therefore provide a useful basis for temporal tic localization, as instance weighting is an inherent part of the model architecture. The instance-level approaches used for RF and particularly LSTM provided less indication of such temporal differentiation. However, attention scores are not equivalent to tic predictions, and without frame-level ground-truth annotations, it cannot be determined whether highly attended instances reliably correspond to tic events.

However, the relevance of instance-level analyses extends beyond temporal localization. In the present study, this analysis revealed differences in temporal score patterns across models, providing additional insights into model behavior. This is consistent with previous work on MIL-based stress detection from facial videos, which also highlighted the interpretative value of instance-level analyses ~\cite{bruegge2026stress}.

\subsection{Limitations and Future Work}

A key limitation of the considered datasets is the lack of frame- or segment-level ground-truth annotations, which prevented quantitative evaluation of temporal tic localization. Future work should therefore include temporally annotated independent test data to evaluate and compare the instance-level signals produced by different MIL approaches.

A further limitation is the limited representation of challenging movement patterns. Results on the challenge set showed that weak tics and tic-like non-tic movements were particularly difficult to distinguish, while ambiguous clips were excluded during dataset construction. Future datasets should therefore include a greater number and diversity of motor tics across different movement intensities, as well as challenging non-tic movements, to improve discrimination beyond general movement characteristics. For future clinical validation, the inclusion of other hyperkinetic movement disorders, such as myoclonus and chorea, would be particularly valuable to assess the specificity of the models for motor tics. To expand the available training data, approaches such as data augmentation or synthetic data generation could be explored. While the augmentation strategy investigated in this study did not improve performance, synthetic training data have shown promise in cervical dystonia~\cite{image2026stenger} and may represent a potential direction for future research on motor tic detection. In addition, it has to be investigated if the consideration of RGB-depth video information can enhance the classification accuracy further \cite{buker2021HRDepthNet}.

Another limitation concerns the labeling of HC clips as \textit{tic-negative} based on diagnostic group membership. As healthy individuals may exhibit extra movements resembling motor tics~\cite{ExtraMovementsHealthyPeople_Bartha_2023}, this labeling strategy may have encouraged the models to learn group-specific movement characteristics. However, the strong classification performance on the independent test set, which exclusively comprised subjects with GTS, demonstrates that the models were able to discriminate between \textit{tic-positive} and \textit{tic-negative} clips within the clinical population. 

Finally, alternative movement representations could be investigated. While the handcrafted features provided effective representations for clips-level classification, models operating directly on keypoint trajectories, such as graph-based neural networks, could learn spatial and temporal patterns with less reliance on predefined descriptors. The present RGB experiments were limited by fixed-size crops, a batch size of one clip, manual hyperparameter selection, and the absence of image-based augmentation. Future work could therefore investigate adaptive person-centered crops, body segmentation, visual augmentation, pretrained spatiotemporal encoders, and more advanced multimodal fusion strategies. A modality-level explanation analysis could additionally determine whether RGB information contributes meaningfully within combined models.

\section{Conclusion}
\label{sec:conclusion}

This study investigated weakly supervised motor tic detection in whole-body videos using 10-second clip-level labels. Across classifier architectures, the evaluated models achieved comparable performance and generalized well to the independently expert-annotated test set, with the best model reaching an F1 score of 0.868. These findings indicate the feasibility of clip-level motor tic detection using predominantly non-expert training annotations, representing an initial step toward automated clinical tic assessment. 

A major finding is that increasing model complexity did not consistently improve classification performance, while training data composition influenced the resulting error profiles. Weak tics and tic-like non-tic movements containing spontaneous movement remained particularly challenging, highlighting the need for greater coverage of such cases in future datasets.

RGB-only representations showed substantially weaker and less stable performance, while combining RGB and handcrafted features did not improve upon handcrafted features alone. Thus, the additional visual information provided no clear benefit in the present implementation.

Finally, exploratory instance-level analyses indicated greater temporal differentiation for ABMIL than for RF and LSTM, with higher attention coinciding with more pronounced tic-related movement in the examined clip. While this suggests potential for temporal localization, validation against frame-level ground truth is still required. 

Overall, models trained with clip-level labels can use pose-derived motion features to detect motor tics in whole-body videos, with subtle movement discrimination and validated temporal localization remaining key challenges. 

\section*{Author Contributions}
Conceptualization, R. Schulze and L.H; Methodology, R. Schulze, L.H., N.B., R.Schappert, J.V. and V.R; Software, R.Schulze and L.H.; Validation, R.Schulze and L.H.; Formal Analysis, L.H.; Investigation, L.H.; Resources, N.B., R. Schappert, J.V., V.R., C.B. and A.M.; Data Curation, R. Schappert and A.M.; Writing – Original Draft Preparation, R. Schulze and L.H.; Writing – Review \& Editing, R. Schulze, L.H., N.B., R. Schappert, J.V., V.R., C.B., A.M. and S.F.; Visualization, R. Schulze and L.H.; Supervision, S.F.; Project Administration, A.M. and S.F.; Funding Acquisition, C.B and A.M. All authors made substantial intellectual contributions to the interpretation of the results and agree to be accountable for all aspects of the work.

\section*{Funding}
Research activities leading to this publication have been financially supported by the Federal Ministry of Research, Technology and Space (BMFTR) (01ZZ2007 and 16KISA050K) and the German Research Foundation (DFG), Germany (FOR 2698).

\section*{Institutional Review Board Statement}
The study received ethics board approval from the Universities of Lübeck and Dresden, Germany (EK 359092017, Aktenzeichen: 17-156).

\section*{Informed Consent Statement}
Written consent was obtained from all participants.

\section*{Data Availability Statement}
The data used in this study are not publicly available due to privacy and ethical restrictions associated with clinical video recordings.

\section*{Use of Artificial Intelligence}
During the preparation of this manuscript, the authors used ChatGPT to assist with scientific writing, language editing, and improving the clarity, wording, and grammatical accuracy of the text. It was also used for creating the graphical abstract. The authors have reviewed and edited the output and take full responsibility for the content of this publication.

\section*{Conflicts of Interest}
The authors declare no conflict of interest.

\bibliographystyle{unsrtnat}
\bibliography{bib}

\end{document}